\documentclass{article}
\usepackage[T1]{fontenc}
\usepackage{microtype}
\usepackage{graphicx}
\usepackage{booktabs}
\usepackage[hyperfootnotes=false]{hyperref}

\usepackage[preprint]{icml2027}
\hypersetup{pdfsubject={Preprint in machine learning}}
\usepackage{amsmath,amssymb,amsthm,mathtools}
\usepackage{url}
\newtheorem{theorem}{Theorem}
\newtheorem{proposition}[theorem]{Proposition}

\newcommand{\E}{\mathbb E}
\newcommand{\R}{\mathbb R}
\newcommand{\ind}{\perp\!\!\!\perp}
\newcommand{\dd}{\mathrm d}
\newcommand{\Div}{\operatorname{div}}
\newcommand{\tr}{\operatorname{tr}}
\newcommand{\Law}{\mathcal L}
\newcommand{\KL}{\operatorname{KL}}
\newcommand{\MMD}{\operatorname{MMD}}

\newcommand{\ip}[2]{\langle #1,#2\rangle}
\newcommand{\norm}[1]{\lVert #1\rVert}
\newcommand{\pa}{\textsc{PairAdd}}
\newcommand{\full}{\textsc{Full}}
\newcommand{\scalar}{\textsc{Scalar}}

\makeatletter
\newcommand{\publicnotice}{%
  \ifdefined\ispreprint
    \global\icml@noticeprintedtrue
    \begingroup\let\thefootnote\relax
    \footnotetext{\hspace*{-\footnotesep}\Notice@String}\endgroup
  \else
    \printAffiliationsAndNotice{}
  \fi}
\makeatother
\icmltitlerunning{Correcting Stochastic Sampling in Coupled Flow Matching}
\begin{document}
\twocolumn[
\icmltitle{Correcting Stochastic Sampling in Coupled Flow Matching}
\begin{icmlauthorlist}
  \icmlauthor{Yingzhen Zhang}{}
\end{icmlauthorlist}
\icmlkeywords{flow matching, endpoint coupling, rectified flow, stochastic sampling, score matching}
\vskip 0.3in
]
\publicnotice
\begin{abstract}
Coupling noise and data can straighten flow matching paths, yet the same operation changes the drift required for stochastic sampling. For linear interpolation from Gaussian noise, we characterize exactly when the standard velocity-to-score conversion preserves the flow marginals. Any strict reduction in mean squared pairing cost relative to independence violates this criterion. We derive a training-free correction from scale-wise moments of the flow and introduce \pa{}, which estimates the correction with one extra velocity evaluation per sample. On two coupled Swiss roll models, \pa{} recovers 72--77\% of the reduction in squared maximum mean discrepancy achieved by numerical score transport. On a public $512\times512$ text-to-image reflow model, \pa{} reduces FID from 54.86 to 26.49 on 4,329 jointly visible COCO examples using 257 velocity evaluations.
\end{abstract}

\begin{figure}[t]
\centering
\includegraphics[width=\linewidth]{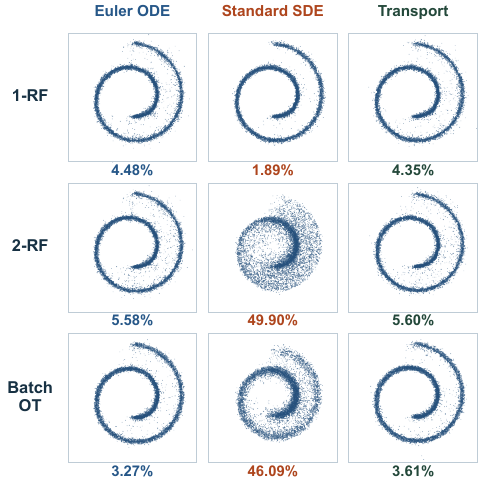}
\caption{\textbf{Changing the score changes where the samples land.}
Each row freezes a different velocity model. Transport replaces the standard SDE's score conversion with a numerical estimate of that model's ODE score. All solvers take 1,024 steps. Both SDEs share Brownian increments. Numbers give the fraction of 8,192 endpoints farther than 0.15 from the spiral. Figure~\ref{fig:paths} compares trajectories and low-cost corrections.}
\label{fig:opening}
\end{figure}

\section{Introduction}
\label{sec:intro}

A velocity field trained by flow matching specifies a deterministic sampler \citep{lipman}. We can also use that field to sample stochastically. This is useful when we want several continuations of the same intermediate state, or when a learning algorithm requires stochastic exploration \citep{singh,flowgrpo}. To preserve the distribution at every time, the stochastic sampler needs a compensating drift. A widely used construction obtains this drift by converting the velocity into a score.

That conversion has a hidden dependence on how the training pairs were formed. With linear interpolation and independent Gaussian noise, the velocity reveals a conditional mean of the noise, which determines the score. Reflow pairs each noise vector with an endpoint generated from it \citep{liu}. Minibatch optimal transport (OT) reorders samples to shorten the paths \citep{pool,tong}. Both operations preserve the noise marginal. They change the conditional mean that the conversion uses.

Figure~\ref{fig:opening} illustrates the consequence. On the same Swiss roll, changing the sampler barely affects the shape learned with independent endpoints. After reflow, the standard stochastic sampler places half the mass away from the spiral. Holding the velocity, diffusion schedule and Brownian increments fixed, a numerical score computed from that velocity restores the spiral. The experiment isolates a drift error that persists with fine integration.

We study two questions. First, precisely which endpoint couplings preserve the validity of the conversion? An incorrect score can still induce the correct marginals if its error generates a divergence-free probability current \citep{gauge}. We give separate conditions for these two properties in terms of the joint law of the endpoints. A consequence is that any strict gain in squared pairing cost over independence rules out preservation of the whole interpolation path by the standard SDE.

Second, how can we correct the sampler using only the frozen velocity model? We project the score error onto scale-wise linear functions of the current state. For an ideal linear interpolant, two endpoint moments determine the entire coefficient curve in each subspace. This observation leads to \pa{}, which evaluates the velocity once at the negative of the starting noise. The extra evaluation is shared across all sampling steps.

We test this approach at two scales. In two dimensions, a matched shuffle control isolates the effect of pairing, and numerical score transport measures how much of the discrepancy can be recovered. On a public text-to-image reflow model, a single extra call restores much of the missing texture and contrast, bringing FID within 4.65 points of the deterministic sampler on the jointly visible COCO subset.

\section{Background and related work}
\label{sec:related}

\paragraph{Stochastic sampling.}
Probability-flow ODEs and score-based SDEs can share time marginals \citep{song,albergo}. This relationship supports several sampling choices for generative interpolants \citep{siT,singh}. Stochastic samplers also appear in evaluations of models trained with optimized pairings \citep{oat}. We ask how the training coupling affects the drift needed to preserve the ODE marginals.

\paragraph{Dependence and score information.}
Data-dependent stochastic interpolants can retain a separate Gaussian component for score estimation \citep{albergodep}. For semidiscrete couplings, \citet{sd} explicitly identify the independence requirement and derive a coupling-specific correction. Our setting allows access to a pretrained velocity field without its original pairing table. The distinction between recovering a transport plan and recovering the score of its intermediate laws is also important. \citet{korotin} establish inverse flow-matching results in one dimension and within a jointly Gaussian class. Appendix~\ref{app:inverse} gives a smooth example in which two different couplings yield identical densities and velocities at every time.

\paragraph{Correcting a field.}
The projection we use specializes score matching \citep{hyv} with an arbitrary reference field \citep{maoutsa}. Wavelets have been used for conditional score models \citep{wave} and for closed-form estimation of wavelet score coefficients \citep{finn}. A related Stein correction for diffusion ODEs minimizes step-wise error to a clean target \citep{stein}. Our target is the score of a fixed flow. We exploit the time dependence imposed by linear interpolation to estimate the correction at the noise endpoint. Antithetic noise has been used to couple generated outputs \citep{jia} and to cancel odd reconstruction errors in anomaly detection \citep{afr}. We use the odd part of an endpoint prediction to estimate a cross-moment for one stochastic trajectory.
\section{Which couplings admit the usual SDE?}
\label{sec:compat}

Let $Z\sim\mathcal N(0,I_d)$ and $X$ have finite second moment. Their joint law is the training coupling. Write $k=1-t$ for $t\in(0,1)$ and let
\begin{equation}
 Y_t=kZ+tX,\;\; q_t=\Law(Y_t),\;\;
 v_t(y)=\E[X-Z\mid Y_t=y].
 \label{eq:fm}
\end{equation}
We use $q_t$ for both the law and its density. Differentiation against smooth test functions gives $\partial_t q_t=-\Div(q_t v_t)$. Define the score $s_t=\nabla\log q_t$ and the usual conversion
\begin{equation}
 m_t(y)=\frac{t v_t(y)-y}{k}
       =-\frac{\E[Z\mid Y_t=y]}{k}.
 \label{eq:raw}
\end{equation}
The second equality holds for every coupling. Under independence, differentiating the Gaussian convolution gives $m_t=s_t$. Dependence invalidates that argument.

Consider the forward sampler from noise to data
\begin{equation}
 \dd U_t=\left[v_t(U_t)+\tfrac12 g_t^2 h_t(U_t)\right]\dd t
                  +g_t\,\dd W_t ,
 \label{eq:sde}
\end{equation}
where $W$ is Brownian motion and $g_t$ is a deterministic scalar. We call $h$ \emph{compatible} on a time interval if starting from the correct law at any interior time preserves $q_t$ at all later times in the interval. Assume $g$ is continuous and positive there, the densities are positive with integrable weak gradients, and the Fokker--Planck equation is well posed. Equalities of fields are almost everywhere. We use weak equations and assume the integrability needed for the stated moments.

Subtracting the continuity equation from the Fokker--Planck equation gives the precise condition
\begin{equation}
 \Div\{q_t(h_t-s_t)\}=0 .
 \label{eq:current}
\end{equation}
In particular, $h=s$ suffices. An error orthogonal in $L^2(q_t)$ to all gradients also suffices \citep{gauge,observe}. We first give a simple way to rule out this second possibility.

\subsection{A cost reduction forces a variance defect}
\label{sec:moment}

For an orthogonal projector $P$ of rank $r$, define
\begin{align}
 C_P &=\E\ip{PZ}{PX}, \nonumber\\
 B_P(t;h)&= r+\E\ip{PY_t}{P h_t(Y_t)} .
 \label{eq:defect}
\end{align}
A compatible field must have $B_P=0$, by testing \eqref{eq:current} with $\norm{Py}^2/2$. In fact, if $U_t$ has law $q_t$, the instantaneous rate of change of its projected second moment in excess of the ODE rate is $g_t^2 B_P(t;h)$, by It\^o's formula.

\begin{proposition}[Cost and stochastic drift]
\label{prop:cost}
For every coupling and every $P$,
\begin{equation}
 B_P(t;m)=-\frac{t}{k} C_P .
 \label{eq:cost}
\end{equation}
Any strict reduction in $\E\norm{X-Z}^2$ relative to independent endpoints with the same marginals makes $m$ incompatible on every open subinterval of $(0,1)$.
\end{proposition}
\begin{proof}
Equation~\eqref{eq:raw} gives $k B_P=k r-\E\ip{PY_t}{PZ}=-t C_P$. The cost reduction is $2C_I$ because the independent cross-moment vanishes.
\end{proof}

For example, a squared-cost minibatch assignment can always choose the original random matching. If it improves cost with positive probability, the expected cost for a uniform row strictly decreases. The proposition applies even though both endpoint marginals are unchanged. Reflow can be assessed by its cross-moment without assuming it solves an OT problem.

The sign in \eqref{eq:cost} describes a process initialized at the correct law. It need not determine the sign of every terminal statistic after the law has drifted. An exactly solvable case illustrates how large the accumulated effect can be. Let $X=Z$ and $g_t^2=2k$. Then $v=0$, $s_t(y)=-y$ and $m_t(y)=-y/k$. The standard SDE has coordinate variance
\[
 V'=-2V+2(1-t),\qquad V(0)=1.
\]
Thus $V(1)=(1-e^{-2})/2\approx0.432$, although the target variance stays at one. Refining an Euler--Maruyama discretization cannot remove this discrepancy.

\subsection{An exact test in terms of the endpoints}

The moment test misses nonlinear dependence. To characterize compatibility fully, it suffices to look at pairs of one-dimensional projections in the \emph{same} direction.

\begin{theorem}[Marginals and scores]
\label{thm:char}
Under the conditions above, on any nonempty open subinterval of $(0,1)$, $m$ is compatible if and only if, for every unit $u\in\R^d$,
\begin{equation}
 u^\top Z\ind u^\top X .
 \label{eq:A}
\end{equation}
Moreover $m_t=s_t$ throughout the interval if and only if \eqref{eq:A} holds and, for every such $u$,
\begin{equation}
 \E[(I-uu^\top)Z\mid u^\top Z,u^\top X]=0 .
 \label{eq:B}
\end{equation}
\end{theorem}

\paragraph{Proof idea.}
Rescale $Y_t$ to $X+bZ$, where $b=k/t$. Compatibility forces the resulting densities to follow the heat equation in noise variance. In Fourier space this fixes the joint characteristic function of $(Z,X)$ on collinear arguments. Gaussian tails of $Z$ extend this constraint from an interval to all real $b$, giving \eqref{eq:A}. Score equality also fixes transverse derivatives on the same set, giving \eqref{eq:B}. Appendix~\ref{app:char} proves both directions.

In one dimension, compatibility on an interval requires independence. In two dimensions, take $X=JZ$, where $J$ rotates by $90^\circ$. Each pair of same-direction projections is jointly Gaussian and uncorrelated. Yet, with $H=k^2+t^2$,
\[
 q_t=\mathcal N(0,H I),\qquad m_t(y)-s_t(y)=\frac{tJy}{k H}.
\]
The extra drift circulates along density contours. This example separates a pointwise score error from a distributional error. Even exact score equality need not imply independence in higher dimensions (Appendix~\ref{app:inverse}).

\subsection{Where does the missing score come from?}
\label{sec:pool}

For a minibatch coupling there is a concrete expression. Let $Z_1,\ldots,Z_n$ be independent standard Gaussians and let the data pool be independent of them. Suppose a permutation selects matches using only the centered noises $Z_i-\bar Z$, the data and independent randomness. This covers squared-cost assignment with translation-invariant tie breaking. For a uniform independent row $J$, set $Z=Z_J$ and $X$ equal to its match. Then
\begin{equation}
 k(m_t-s_t)(Y_t)=\E\left[\sum_{i\ne J}Z_i\,\middle|\,Y_t\right].
 \label{eq:pool}
\end{equation}
Indeed $k\bar Z$ is an independent Gaussian component of $Y_t$ with variance $k^2/n$ per coordinate. Differentiating its convolution gives $k s_t(Y_t)=-\E[\sum_i Z_i\mid Y_t]$. Equation~\eqref{eq:raw} retains only one row. Appendix~\ref{app:pool} bounds the squared size of the omitted term by the information in the selected index.

At inference time the original pool is usually unavailable. We can instead estimate the component of the missing drift that controls projected second moments. Appendix~\ref{app:oracle} gives a formal separation between this task and exact pointwise recovery from finitely many velocity queries.
\section{Correcting a frozen velocity field}
\label{sec:method}

We now take a fitted field $v^\theta$ as given. Its ODE starts at standard Gaussian noise and induces laws $q_t^\theta$ with scores $s_t^\theta$. Write $m^\theta$ for \eqref{eq:raw} evaluated with $v^\theta$. The conditional expectation in \eqref{eq:raw} need no longer hold. Sections~\ref{sec:projection} and \ref{sec:transport} target the ODE law directly. Section~\ref{sec:pairadd} uses the ideal interpolation as an approximation.

\subsection{A projected correction from ODE moments}
\label{sec:projection}

Take mutually orthogonal projectors $P_i$ summing to $I$, with ranks $r_i$. We use a single projector in 2D and dyadic image scales in a latent tensor. At fixed $t$, consider
\begin{equation}
 h^a(y)=m^\theta_t(y)+\sum_i a_i P_i y .
 \label{eq:add}
\end{equation}
For $Y\sim q_t^\theta$ let $A_i=\E\norm{P_iY}^2>0$ and $B_i=r_i+\E\ip{P_iY}{P_i m_t^\theta(Y)}$. We suppress $t$ where clear. For conditional flows we can average these moments over conditions to fit shared coefficients, using conditional scores in the risk.

\begin{proposition}[Projection onto scale-wise corrections]
\label{prop:projection}
Assume finite squared risks and integration by parts under $q_t^\theta$. For deterministic $a$, the risk $R(a)=\E\norm{h^a(Y)-s_t^\theta(Y)}^2$ satisfies
\begin{align}
 R(a)-R(0)&=\sum_i\left(A_i a_i^2+2 B_i a_i\right), \label{eq:risk}\\
 a_i^*&=-B_i/A_i,\quad
 R(0)-R(a^*)=\sum_i B_i^2/A_i . \nonumber
\end{align}
\end{proposition}
\begin{proof}
Expand the square. Orthogonality eliminates mixed terms. Stein's identity gives $\E\ip{P_iY}{s_t^\theta(Y)}=-\tr P_i=-r_i$.
\end{proof}

The optimal correction sets each tested moment defect to zero. It leaves errors orthogonal to these linear features unconstrained. In particular, predicting the right band energy may still miss how mass splits between modes.

For numerical work we store $b_i=k a_i$. Differentiating $A_i$ along the ODE gives $A_i'=2\E\ip{P_iY}{v_t^\theta(Y)}$, so
\begin{equation}
 b_i^*(t)=1-\frac{t A_i'(t)/2+k r_i}{A_i(t)} .
 \label{eq:table}
\end{equation}
We estimate the moments and their derivatives on a separate set of ODE trajectories. \full{} fits all bands, while \scalar{} uses $P=I$. Both reuse their tables across trajectories and require one velocity evaluation per SDE step. Estimating these tables incurs a separate calibration cost.

\subsection{A numerical reference in two dimensions}
\label{sec:transport}

When $v^\theta$ is smooth, one can recover the density of its ODE by tracing characteristics backwards \citep{chen,ffjord}. Let $\dot y_\tau=v_\tau^\theta(y_\tau)$ with $y_t=y$. Then
\begin{equation}
 \log q_t^\theta(y)=\log q_0(y_0)
       -\int_0^t \Div v_\tau^\theta(y_\tau)\,\dd\tau .
 \label{eq:back}
\end{equation}
Differentiation with respect to $y$ gives the score \citep{vaitl}. This involves derivatives through the inverse flow. In 2D we instead tabulate log densities on a grid, differentiate spatially and validate against direct differentiation of \eqref{eq:back}. We refer to this sampler as \emph{Transport}. It uses no real target density. It is a numerical reference, distinct from the much cheaper \full{} table.

\subsection{One extra velocity evaluation per sample}
\label{sec:pairadd}

For the ideal interpolant \eqref{eq:fm}, let $C_i=C_{P_i}$ and $D_i=\E\norm{P_iX}^2$. Proposition~\ref{prop:cost} and the quadratic expansion of $A_i$ give
\begin{equation}
 b_i^*(t)=\frac{t C_i}{k^2r_i+2kt C_i+t^2D_i}.
 \label{eq:curve}
\end{equation}
Thus two endpoint moments per band specify an entire curve. Let $W(z)=z+v_0(z)$, using the exact endpoint regression. Then $W(Z)=\E[X\mid Z]$, hence
\begin{align}
 C_i&=\E\ip{P_iZ}{P_i W(Z)},\nonumber\\
 D_i&=\E\norm{P_i W(Z)}^2+\E\norm{P_i(X-W(Z))}^2 .
 \label{eq:gap}
\end{align}
The second term vanishes for a deterministic coupling, as in an ideal reflow map. Batch assignment may retain substantial conditional variance.

\paragraph{The estimator.}
For each starting noise $z$, evaluate $W_\pm=\pm z+v^\theta_0(\pm z)$ under the same condition. Use
\begin{align}
 \widehat C_i&=\left[\tfrac12\ip{P_iz}{P_i(W_+-W_-)}\right]_+ ,\nonumber\\
 \widehat D_i&=\max\left\{\tfrac12\sum_{\pm}\norm{P_iW_\pm}^2,
                         \widehat C_i^2/r_i\right\}.
 \label{eq:pair}
\end{align}
Here $[x]_+=\max(x,0)$. The first estimate discards negative cross-moments. The floor on the second enforces the population Cauchy--Schwarz constraint. These choices stabilize the denominator and restrict the correction to bands with estimated contraction. They can introduce bias.

\begin{algorithm}[t]
\caption{\pa{} for $g_t^2=2(1-t)$}
\label{alg:pa}
\begin{algorithmic}[1]
\REQUIRE Velocity $v^\theta$, noise $z$, projectors $P_i$, grid $0=t_0<\cdots<t_N=1$
\STATE $y\gets z$, $v\gets v_0^\theta(z)$
\STATE Form $W_+$ using $v$ and $W_-$ using $v_0^\theta(-z)$
\STATE Compute $\widehat C_i,\widehat D_i$ by \eqref{eq:pair} once
\FOR{$j=0,\ldots,N-1$}
  \STATE $t\gets t_j$, $k\gets1-t$, $\delta\gets t_{j+1}-t$
  \IF{$j>0$}
    \STATE $v\gets v_t^\theta(y)$
  \ENDIF
  \STATE Compute $\widehat b_i$ by \eqref{eq:curve} with estimated moments
  \STATE $f\gets(1+t)v-y+\sum_i\widehat b_i P_i y$
  \STATE Draw $\epsilon\sim\mathcal N(0,I)$ independently
  \STATE $y\gets y+\delta f+\sqrt{2k\delta}\,\epsilon$
\ENDFOR
\STATE \textbf{return} $y$
\end{algorithmic}
\end{algorithm}

Substituting \eqref{eq:pair} in \eqref{eq:curve} gives \pa{} (Algorithm~\ref{alg:pa}). With $g_t^2=2k$, $b_i$ enters the drift directly. The solver never evaluates a singular score at $t=1$. An $N$-step run costs $N+1$ velocity evaluations and no calibration trajectories. The draw $z$ also initializes the trajectory. The coefficients therefore depend on its history, outside the deterministic projection guarantee.

\paragraph{What the two predictions estimate.}
For an ideal model, averaging the cross-moment predictions at opposite noises eliminates the even component of $W$ exactly. Before clipping, the result is unbiased for $C_i$ and has variance no greater than the estimate from $z$ alone. The nonlinear ratio in \eqref{eq:curve} is a plug-in approximation. Appendix~\ref{app:error} quantifies its finite-rank error and relates coefficient error to a path-space divergence.

\paragraph{When is the projection exact?}
Consider a deterministic map $X=\sum_i\lambda_i P_i Z$ with $\lambda_i\geq 0$. Writing $\ell_i=k+t\lambda_i$, the true score in band $i$ is $-P_i y/\ell_i^2$ and the standard conversion is $-P_i y/(k\ell_i)$. Their difference equals $t\lambda_i P_i y/(k\ell_i^2)$, precisely \eqref{eq:curve} divided by $k$ and applied to $P_i y$. Thus population calibration recovers the entire score for this family, including different amounts of contraction at each scale.
\section{Controlled experiments in two dimensions}
\label{sec:2d}

\begin{figure*}[t]
\centering
\includegraphics[width=\textwidth]{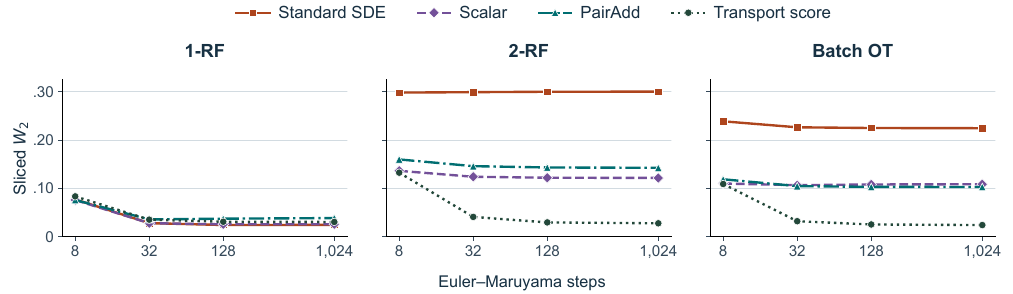}
\caption{\textbf{Step refinement on the Swiss roll.} Sliced Wasserstein distance to independent target samples, with 128 projection angles. The standard SDE plateaus far from the target for the two dependent couplings. The numerical score also needs enough integration steps. All curves use the same 8,192 starting points.}
\label{fig:steps}
\end{figure*}

\paragraph{Design.}
We train small velocity networks on a Gaussian, an eight-component Gaussian mixture, a Swiss roll and two moons. For each, 1-RF uses independent noise and data. The 2-RF student trains on noise paired with the endpoint of the 1-RF teacher's ODE. Batch OT solves a squared-distance assignment within each minibatch. Each comparison freezes the learned field. We use common initial noise and shared Brownian increments across stochastic arms, with $g_t^2=2(1-t)$ unless specified. We vary the number of Euler ODE and Euler--Maruyama SDE steps over $8,32,128,1024$.

We report two different distances. A paired kernel statistic estimates squared maximum mean discrepancy ($\MMD^2$) to the \emph{same model's} 512-step midpoint ODE \citep{gretton}. Sliced $W_2$ compares to a separate sample from the \emph{real target}. We fix one training seed. All 95\% intervals below quantify sampling variation conditional on fitted models and calibration, excluding training uncertainty. Appendix~\ref{app:2d} specifies the estimators, training and controls.

\subsection{Does the discrepancy persist with more steps?}

Figure~\ref{fig:steps} shows a persistent gap for 2-RF and Batch OT. With 1,024 steps, the 2-RF model has sliced $W_2$ of $0.033$ with Euler and $0.301$ with the standard SDE. On the same grid, 1-RF gives $0.033$ and $0.024$. The control matters because the learned ODE can itself fit the target imperfectly.

\begin{table}[t]
\caption{\textbf{Effect of a single calibrated coefficient.} $10^3\MMD^2$ to each model's midpoint ODE at 1,024 steps. Each cell gives standard SDE $\to$ \scalar{}. Small negative estimates are possible near zero.}
\label{tab:four}
\centering
\small
\setlength{\tabcolsep}{3pt}
\begin{tabular}{@{}lrrr@{}}
\toprule
Target & 1-RF & 2-RF & Batch OT\\
\midrule
Gaussian & $.017\to.016$ & $2.51\to.001$ & $2.57\to{-.003}$\\
Mixture & $.125\to.119$ & $37.62\to13.14$ & $34.60\to9.77$\\
Swiss roll & $.086\to.104$ & $18.78\to4.17$ & $13.44\to2.68$\\
Moons & $0\to{-.007}$ & $41.38\to9.61$ & $37.89\to8.43$\\
\bottomrule
\end{tabular}
\end{table}

Table~\ref{tab:four} tests how far the moment correction alone goes. Let $G$ denote the reduction in $\MMD^2$ from standard to \scalar{}. Averaging $(G_{\rm 2\text{-}RF}+G_{\rm OT})/2-G_{\rm 1\text{-}RF}$ equally over the four targets gives $0.01762$ with interval $[0.01661,0.01864]$ in unscaled units. All four contrasts are positive. The corrected Gaussian is close to the reference. The non-Gaussian targets retain a substantial discrepancy.

\paragraph{Controlling for additional training.}
The 2-RF model sees synthetic endpoints and an extra round of optimization. In a separate Swiss roll comparison we train a second student on the same teacher endpoints, shuffling whole noise vectors within each minibatch. This preserves the endpoint sets, initialization, times and update count. Among 16,384 draws, the fraction with radius above $1.8$ changes from $34.22\%$ under midpoint ODE to $8.58\%$ under a 512-step standard SDE for 2-RF. For the shuffled student it changes from $34.47\%$ to $34.91\%$. Replacing $m^\theta$ with the numerical score yields $34.72\%$ for each. The reduction in $\MMD^2$ for 2-RF exceeds that for the shuffled student by $0.01798$ $[0.01710,0.01886]$. Reducing the noise amplitude to $0.8\sqrt{1-t}$ lowers this contrast to $0.00487$.

\subsection{How much does each correction recover?}

\begin{table}[t]
\caption{\textbf{Swiss roll, 1,024 steps.} $10^3\MMD^2$ to the model ODE. All four samplers are stochastic. Transport uses a numerical density grid. \pa{} needs one extra network evaluation.}
\label{tab:swiss}
\centering
\small
\setlength{\tabcolsep}{4pt}
\begin{tabular}{@{}lrrrr@{}}
\toprule
Training & Standard & \scalar{} & \pa{} & Transport\\
\midrule
1-RF & 0.086 & 0.104 & 0.157 & 0.034\\
2-RF & 18.780 & 4.174 & 5.233 & $-0.010$\\
Batch OT & 13.436 & 2.678 & 2.998 & $-0.086$\\
\bottomrule
\end{tabular}
\end{table}

The numerical score brings both coupled models close to the ODE in Table~\ref{tab:swiss}. The mean improvement over \scalar{} is $0.00347$ $[0.00303,0.00392]$ in unscaled $\MMD^2$. The fraction farther than 0.15 from the spiral under 2-RF drops from $49.90\%$ to $5.60\%$, close to Euler's $5.58\%$. At eight steps even Transport places $57.80\%$ outside this band. A good drift cannot compensate for arbitrary step size.

Dividing the improvement of \pa{} over the standard SDE by the improvement of Transport gives $72.1\%$ for 2-RF and $77.2\%$ for Batch OT. Local shape recovery is weaker. For 2-RF, \pa{} still puts $35.72\%$ outside the spiral band, compared with $31.54\%$ for \scalar{}. For 1-RF, \pa{} worsens sliced $W_2$ to real samples from $0.0244$ to $0.0386$. Appendix~\ref{app:refresh} tests the additional information available from local density calculations.

\section{Stochastic sampling of image models}
\label{sec:image}

\begin{figure*}[t]
\centering
\setlength{\tabcolsep}{1pt}
\begin{tabular}{@{}cccccc@{}}
\small Midpoint ODE & \small Standard SDE & \small Terminal gain & \small \scalar{} & \small \full{} & \small \pa{}\\
\includegraphics[width=.161\textwidth]{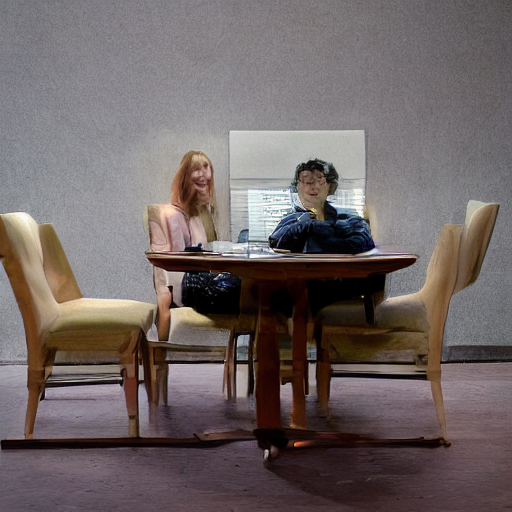}&\includegraphics[width=.161\textwidth]{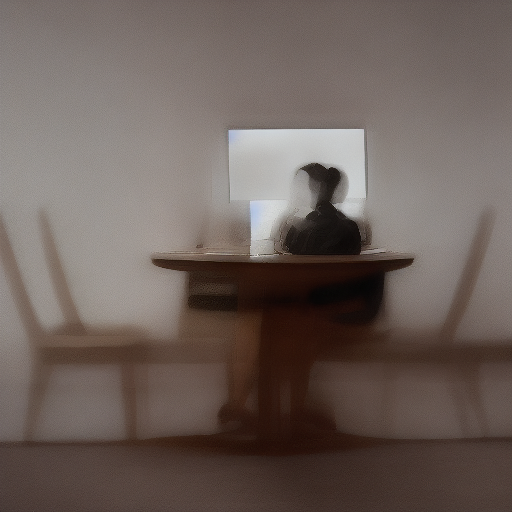}&\includegraphics[width=.161\textwidth]{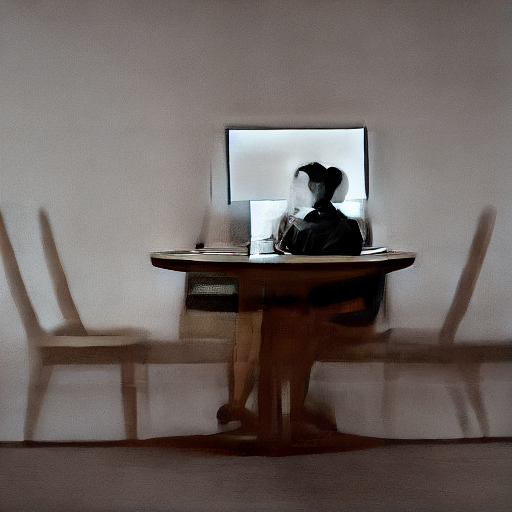}&\includegraphics[width=.161\textwidth]{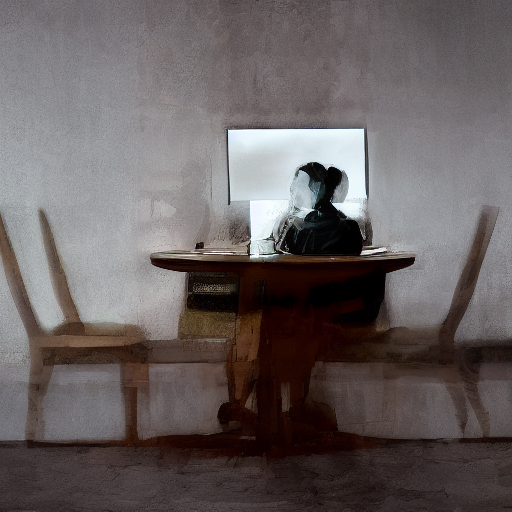}&\includegraphics[width=.161\textwidth]{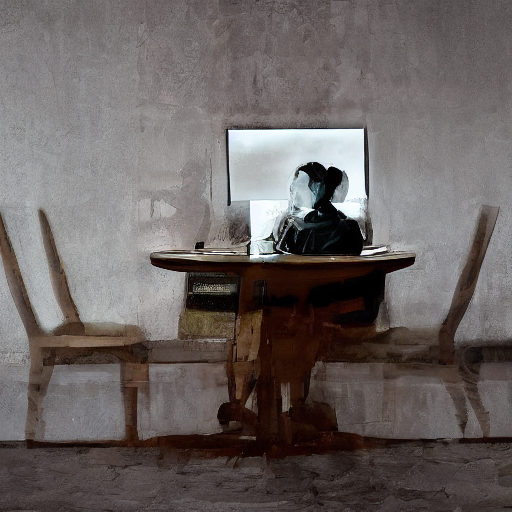}&\includegraphics[width=.161\textwidth]{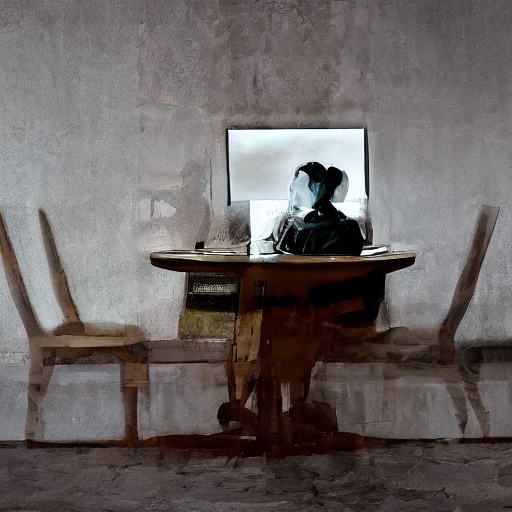}\\[-1pt]
\includegraphics[width=.161\textwidth]{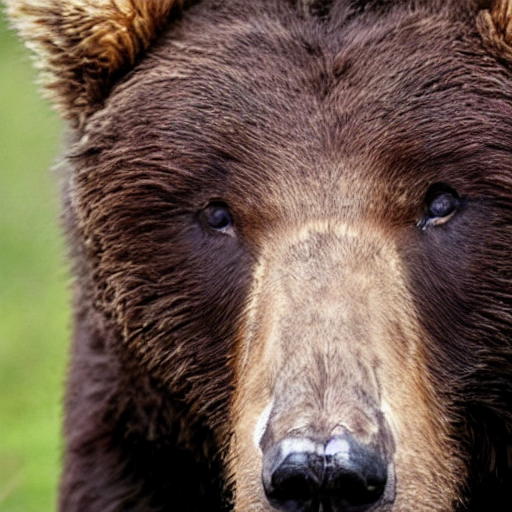}&\includegraphics[width=.161\textwidth]{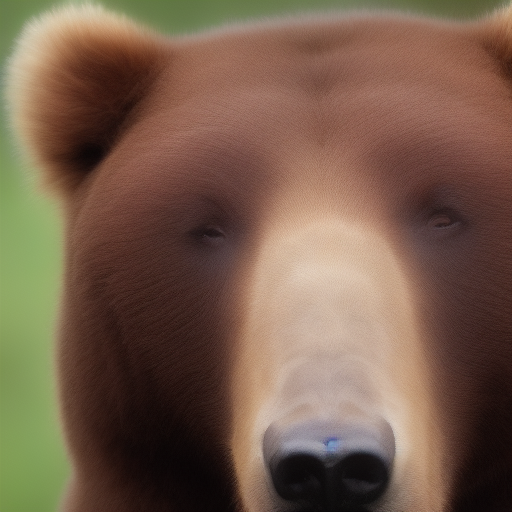}&\includegraphics[width=.161\textwidth]{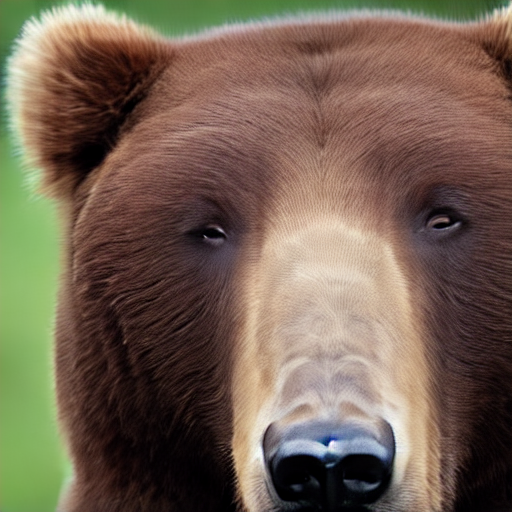}&\includegraphics[width=.161\textwidth]{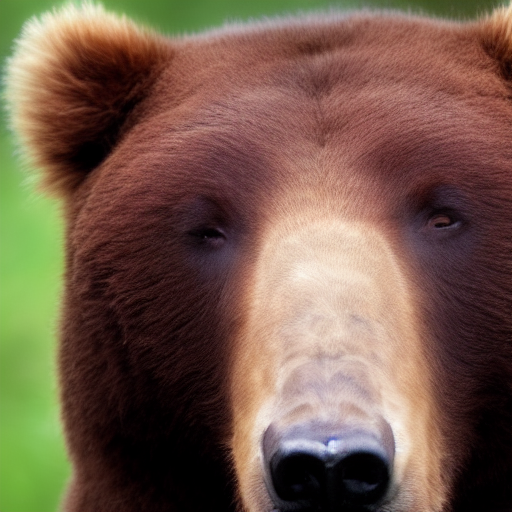}&\includegraphics[width=.161\textwidth]{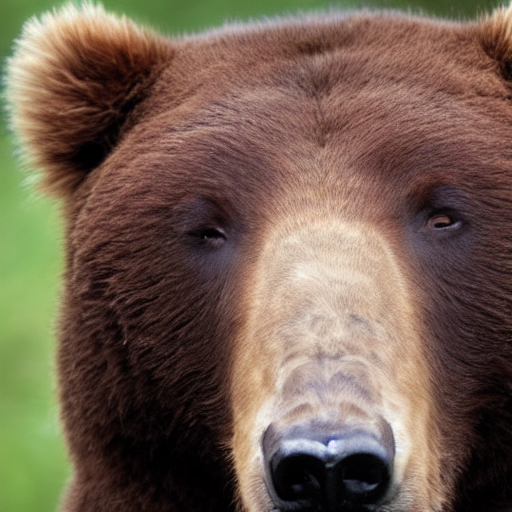}&\includegraphics[width=.161\textwidth]{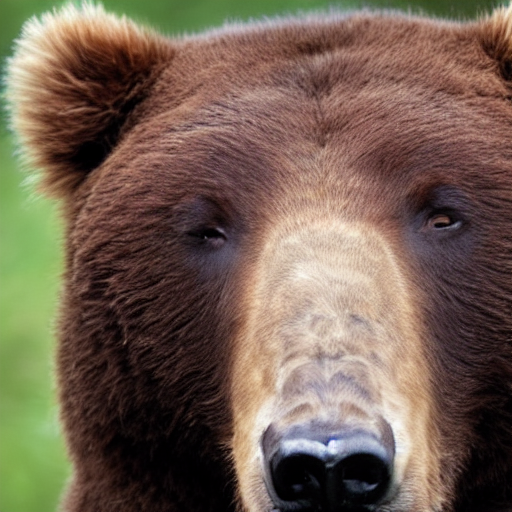}\\[-1pt]
\includegraphics[width=.161\textwidth]{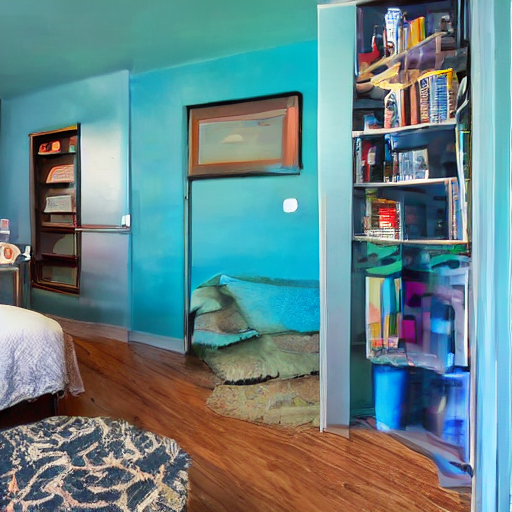}&\includegraphics[width=.161\textwidth]{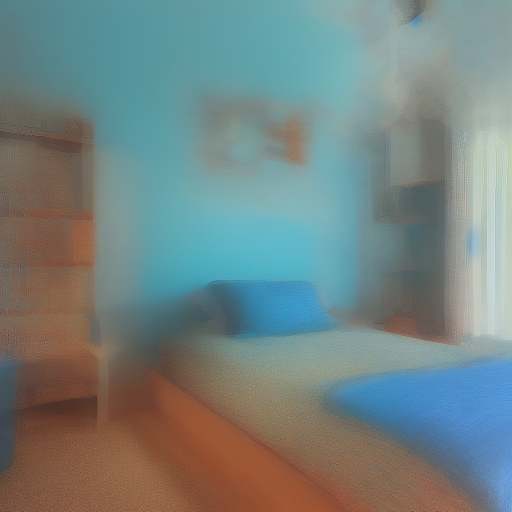}&\includegraphics[width=.161\textwidth]{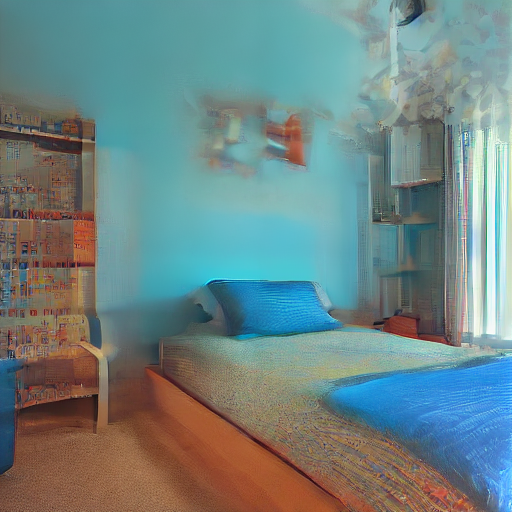}&\includegraphics[width=.161\textwidth]{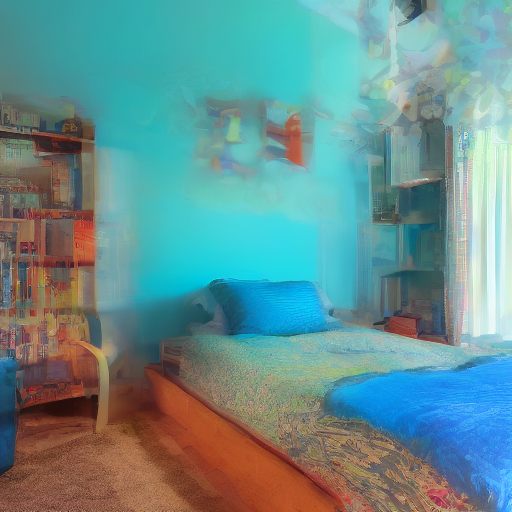}&\includegraphics[width=.161\textwidth]{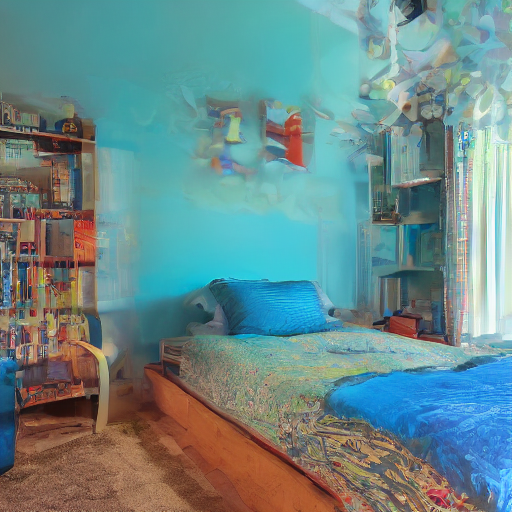}&\includegraphics[width=.161\textwidth]{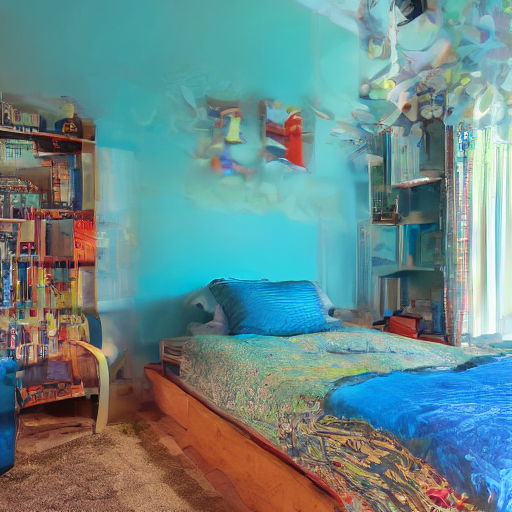}
\end{tabular}
\caption{\textbf{First three COCO validation inputs in fixed order.} All columns share the initial noise in each row. The stochastic methods share Brownian increments. Terminal gain rescales the final latent from the standard SDE. The bear's fur and the edges of furnishings illustrate how the methods affect fine texture and contrast. The original $512\times512$ returns are shown without individual contrast adjustment.}
\label{fig:coco}
\end{figure*}

\subsection{A diagnostic on class-conditional image flows}

We first test the moment prediction on the public CIFAR-10 models of \citet{cheng}. Their class-conditional OT method (C$^2$OT) matches endpoints within classes, preserving the class-conditional noise prior. This makes it possible to probe dependence even when the source is standard Gaussian for every class.

We estimate $B_P(t;m^\theta)/r$ from 640 ODE trajectories using the projection onto $4\times4$ block averages. At $t=1/2$ this statistic is $-0.007$ for independent FM and $-0.220$ for C$^2$OT. The paired difference is $-0.213$ $[-0.220,-0.206]$. The predicted energy loss is also visible at the endpoint. On 640 fresh starts, a six-band correction reduces the absolute gap in projected energy to the model ODE by $55.2\%$ for C$^2$OT and $4.1\%$ for independent FM. Appendix~\ref{app:cifar} gives the time course. These measurements use our stochastic sampler on the released weights.

\subsection{Text-to-image generation at 512 pixels}

We use the public 95k-step text-conditioned 2-RF checkpoint from Stable Diffusion 1.5 \citep{insta}. We work in its $4\times64\times64$ latent space, decode to $512\times512$ and apply no additional classifier-free guidance. Section~\ref{sec:2d} isolates the effect of pairing. Here we measure the practical effect of changing the stochastic drift on a fixed generator.

\paragraph{Samplers and cost.}
Our main comparison uses 128 midpoint ODE steps or 256 Euler--Maruyama steps. We use seven orthogonal Haar bands for \full{} and \pa{}. \full{} and \scalar{} use the same offline set of 512 trajectories with 64 midpoint steps, equivalent to 65,536 individual velocity evaluations. This cost is shared across samples. \pa{} needs no offline trajectories. As a control for simply amplifying output, \emph{terminal gain} rescales each band of the final standard SDE latent to match calibration-set RMS ratios before decoding. See Appendix~\ref{app:image} for details.

\begin{table*}[t]
\caption{\textbf{COCO 2017 validation.} Each FID column uses the same real IDs across its rows. All includes every return, including black replacements. Shared restricts to 4,329 IDs visible for all six methods. KID ($\times10^3$), MUSIQ and CLIP cosine use this same subset. Flag counts are out of 5,000. NFE counts online velocity evaluations.}
\label{tab:coco}
\centering
\small
\begin{tabular*}{\linewidth}{@{\extracolsep{\fill}}lrrrrrrr@{}}
\toprule
Sampler & NFE & Flags & FID all $\downarrow$ & FID shared $\downarrow$ & KID $\downarrow$ & MUSIQ $\uparrow$ & CLIP $\uparrow$\\
\midrule
Midpoint ODE & 256 & 44 & 22.14 & 21.84 & 2.45 & 68.63 & .30587\\
Standard SDE & 256 & 325 & 71.39 & 54.86 & 18.41 & 36.93 & .29379\\
Terminal gain & 256 & 464 & 60.75 & 31.91 & 7.05 & 60.93 & .30442\\
\scalar{} & 256 & 69 & 33.91 & 31.87 & 7.13 & 62.23 & .30226\\
\full{} & 256 & 47 & 27.87 & 27.05 & 4.60 & 67.35 & .30373\\
\pa{} & 257 & 49 & 27.39 & 26.49 & 4.27 & 66.51 & .30402\\
\bottomrule
\end{tabular*}
\end{table*}

\subsection{Does image quality improve against real data?}

We select one caption per image from the 5,000 validation images of COCO 2017 \citep{coco}. The safety checker replaces flagged outputs with black images. We keep all returns for a system-level comparison and separately compare common visible subsets. Our planned primary comparison covered the ODE, standard SDE and \full{}. Of 5,000 triples, 4,634 were jointly visible. This is $92.68\%$, below our prespecified $95\%$ coverage requirement. On these triples, FID \citep{fid} was $20.91$, $53.84$ and $26.24$, respectively. The change from the standard SDE to \full{} ranged from $-27.87$ to $-27.41$ across ten leave-one-group-out comparisons.  

Table~\ref{tab:coco} expands the comparison to all six samplers. On the 4,329 common visible IDs, \pa{} reduces FID by $28.37$ relative to the standard SDE and remains $4.65$ above the ODE. It also improves paired KID \citep{kid}, no-reference image quality \citep{musiq} and image--text cosine \citep{clip}. Its small FID advantage over \full{} is exploratory. Terminal gain recovers some visible detail (Figure~\ref{fig:coco}) but has the most flagged returns. Because visibility depends on the sampler, neither comparison identifies quality on all original, unfiltered outputs. FID also depends on sample size \citep{chong}. Comparisons should stay within a column.

\subsection{Are the results explained by coarse integration?}

On a separate set of 32 fixed prompts with eight starts each, we increase SDE steps from 64 to 512, coupling Brownian paths across grids. Among 247 cases visible across the tested grids and methods, standard SDE MUSIQ changes from $36.76$ to $37.06$ and \full{} from $67.03$ to $67.39$. At 512 online evaluations, 249 jointly visible triples give MUSIQ $68.37$ for midpoint ODE, $36.98$ for standard SDE and $67.36$ for \full{}. The paired gain over standard is $30.38$ $[29.01,31.76]$. For this schedule and checkpoint, taking smaller steps alone leaves a large gap.

\subsection{Which scales account for the visible differences?}

In a separate ablation with 496 complete groups, activating only the two finest latent bands increases decoded detail RMS at 2--16 pixels from $8.31$ to $20.98$. Activating only the other five gives $9.31$, and all seven give $21.35$. The coarse bands have a larger effect on block-level brightness contrast ($42.11$ versus $40.90$ for fine alone, from $37.39$). The finest two bands occupy $93.75\%$ of the latent coordinates, so the interventions differ in dimension. These readouts distinguish loss of spatial contrast from a shift in global brightness. They do not identify a single latent band with a particular visual artifact.

\paragraph{How closely does \pa{} approximate the calibrated drift?}
We compare the estimated coefficients on 256 starts to \full{} on a separate set of 1,024 ODE trajectories. Maximizing over all within-prompt assignments of these empirical samples bounds their RMS drift difference at $17.9\%$ of the RMS correction made by \full{}. This comparison addresses dependence between estimated coefficients and states. Appendix~\ref{app:empirical} details the calculation.
\section{Conclusion}

Reducing the mean squared distance between training pairs changes the stochastic drift required to follow the interpolating distribution. The projection criterion explains when this change is unavoidable, and the cost identity gives a simple diagnostic. For a frozen model, scale-wise calibration turns this diagnostic into a correction. \pa{} estimates an entire schedule with one extra velocity evaluation per sample.

Our results point to a useful division of labor. Global moments recover much of the texture and contrast in the image model. Local density information resolves the tightly curved structure of the Swiss roll. An important next step is to capture that local information at a cost comparable to the endpoint estimate.

\paragraph{Scope.}
The characterization assumes linear interpolation from Gaussian noise and scalar, time-dependent diffusion. The text-to-image results concern fidelity and alignment for one reflow checkpoint. Measuring diversity at a fixed start and testing matched high-resolution 1-RF and 2-RF checkpoints are natural extensions.

\section*{Impact Statement}
Stochastic samplers can change both image fidelity and how often a deployed safety checker intervenes. The substantial changes in flag rates here warrant evaluating the checker together with any sampler change. Flag rates alone cannot identify harmful content or false positives. More realistic generation can also facilitate misleading imagery. We keep the checkpoint's safety mechanism active and report its interventions.

\section*{AI Disclosure Statement}
OpenAI Codex assisted with mathematical derivations, literature search, experiment implementation, analysis, figure preparation and drafting. Checks included analytic examples, comparisons of numerical scores against automatic differentiation, and independent numerical evaluations of the FID matrix calculation. The text-to-image model under study produced the samples in Figure~\ref{fig:coco}.

\clearpage
\appendix
\onecolumn
\section{Compatibility and the information in a velocity field}
\label{app:char}

\subsection{Proof of Theorem~\ref{thm:char}}
\label{app:proof}

We first specify the weak formulation. For a smooth compactly supported test function $f$,
\[
 \frac{\dd}{\dd t}\E f(Y_t)=\E\ip{\nabla f(Y_t)}{v_t(Y_t)}.
\]
The SDE adds $\frac12 g_t^2\E[\ip{\nabla f(Y_t)}{h_t(Y_t)}+\Delta f(Y_t)]$ to this derivative at the correct law. The two weak equations agree exactly when \eqref{eq:current} holds. Uniqueness of the forward equation for the chosen drift and diffusion then gives compatibility. For the quadratic test in Proposition~\ref{prop:cost}, apply a cutoff on balls of growing radius. Finite second moments and Jensen's inequality for \eqref{eq:raw} justify the limit.

Put $b=(1-t)/t$, $H_b=X+bZ$, and write $p_b$ for its density and $a_b(x)=\E[Z\mid H_b=x]$. The relation $Y_t=tH_b$ gives
\[
 m_t(tx)=-a_b(x)/(tb),\qquad s_t(tx)=\nabla\log p_b(x)/t .
\]
Thus the two conditions of interest are
\begin{align}
 \text{compatibility}\quad &\Longleftrightarrow\quad
 \Div(p_b a_b+b\nabla p_b)=0, \label{eq:weakcol}\\
 \text{score equality}\quad &\Longleftrightarrow\quad
 p_b a_b+b\nabla p_b=0. \label{eq:strongcol}
\end{align}
These are distributional identities in position. By differentiation under the expectation, $\partial_b p_b=-\Div(p_b a_b)$. Consequently \eqref{eq:weakcol} is equivalent to $\partial_b p_b=b\Delta p_b$.

\paragraph{The longitudinal condition.}
Let $\Phi(\lambda,\xi)=\E\exp(i\lambda^\top Z+i\xi^\top X)$ for real arguments. Taking Fourier transforms, the heat equation reads
\[
 \partial_b\Phi(b\xi,\xi)=-b\norm{\xi}^2\Phi(b\xi,\xi).
\]
For fixed real $\xi$, $\Phi(b\xi,\xi)$ is entire in complex $b$. On each compact set the modulus of the integrand and its derivatives is bounded by a polynomial in $\norm Z$ times $\exp(M\norm Z)$ for finite $M$. The Gaussian noise marginal gives an integrable envelope regardless of the dependence on $X$. It follows that $\exp(b^2\norm{\xi}^2/2)\Phi(b\xi,\xi)$, constant on an open interval, is constant everywhere. Evaluating at zero gives
\begin{equation}
 \Phi(b\xi,\xi)=e^{-b^2\norm{\xi}^2/2}\Phi(0,\xi).
 \label{eq:col}
\end{equation}
For $\xi=c u$, $c\ne0$, choose $b=a/c$. Equation~\eqref{eq:col} factorizes the joint characteristic function of $(u^\top Z,u^\top X)$ at every $(a,c)$, with $c=0$ by continuity. This proves \eqref{eq:A}. Conversely \eqref{eq:A} gives \eqref{eq:col} directly. Differentiation and inversion in the sense of distributions give \eqref{eq:weakcol}.

\paragraph{The transverse condition.}
Taking Fourier transforms in \eqref{eq:strongcol} gives
\begin{equation}
 \nabla_1\Phi(b\xi,\xi)=-b\xi\Phi(b\xi,\xi),
 \label{eq:vec}
\end{equation}
where $\nabla_1$ differentiates in the first argument. Its component parallel to $\xi$ follows from \eqref{eq:col}. For $\xi=cu$ the remaining components vanish exactly when
\[
 \E\left[(I-uu^\top)Z\exp\{i(a u^\top Z+c u^\top X)\}\right]=0 .
\]
For the forward implication, the same analytic continuation in $b$ extends this equality to all $a,c$. Uniqueness of Fourier transforms of finite signed measures gives \eqref{eq:B}. Conversely, conditioning on the two scalar projections gives the displayed equality, which together with \eqref{eq:A} implies \eqref{eq:vec}. At $\xi=0$ use $\E Z=0$. This completes the proof.

\subsection{What can be inferred about a coupling?}
\label{app:inverse}

In $d\ge2$, perturb the density $f_0$ of two independent standard Gaussian vectors. For smooth compactly supported $h$ such that $D^2h$ is nonzero, set
\[
 D=\partial_{z_1}\partial_{x_2}-\partial_{z_2}\partial_{x_1},
 \qquad f_\epsilon=f_0+\epsilon D^2h .
\]
Both marginals are unchanged by integration by parts. For sufficiently small nonzero $\epsilon$, the perturbed density is positive and dependent. Its characteristic function differs from the product by a multiple of $(\lambda_1\xi_2-\lambda_2\xi_1)^2\widehat h(\lambda,\xi)$. The difference and all its first derivatives vanish when $\lambda$ and $\xi$ are collinear. Thus the laws of $Y_t$ and their first-moment measures $\E[(X-Z)\mathbf 1_{\{Y_t\in\cdot\}}]$ coincide for the two couplings. The ideal velocities and scores agree for all interior times. The perturbation leaves the jointly Gaussian family, consistent with the restricted inverse results of \citet{korotin}.

\subsection{A finite-pool bound}
\label{app:pool}

Under the assumptions of Section~\ref{sec:pool}, for any orthogonal projector $P$ and $n\ge2$,
\begin{equation}
 k^2\E\norm{P(m_t-s_t)(Y_t)}^2\le 2(n-1)\log n .
 \label{eq:poolbound}
\end{equation}
Let $L$ be the matched data index and $F$ consist of $J$, $Z_J$, the data pool and the independent random seed. Then $H=\sum_{i\ne J}Z_i$ is independent of $F$ with law $\nu=\mathcal N(0,(n-1)I)$. Since $Y_t$ is a function of $(F,L)$, \eqref{eq:pool} and Jensen's inequality bound the left side by $\E\norm{\E[H\mid F,L]}^2$. The Gaussian exponential moment bound gives, for any law $\mu$ with mean $m_\mu$,
\[
 \KL(\mu\|\nu)\ge\sup_{\lambda}\{\lambda^\top m_\mu-(n-1)\norm\lambda^2/2\}
                   =\norm{m_\mu}^2/[2(n-1)] .
\]
Apply this conditionally to $\Law(H\mid F,L)$ and average. The expected relative entropy equals the conditional mutual information $I(H;L\mid F)$, bounded by $\log n$ since $L$ takes at most $n$ values. This proves \eqref{eq:poolbound}. The bound concerns total squared error. Dividing by rank yields a smaller per-coordinate bound in large subspaces for a fixed pool size.

\subsection{Pointwise recovery with finitely many velocity queries}
\label{app:oracle}

\begin{proposition}
Fix $0<t_*<1$ and $y_*\in\R$. A deterministic algorithm with finitely many adaptive point queries to the ideal velocity cannot recover $s_{t_*}(y_*)$ exactly for every smooth positive coupling of two univariate standard Gaussians.
\end{proposition}
\begin{proof}
Use orthonormal coordinates $w=cz+dx$, $b=-dz+cx$ with $L=\sqrt{(1-t_*)^2+t_*^2}$, $c=(1-t_*)/L$ and $d=t_*/L$. Then $Y_{t_*}=Lw$ and $w_*=y_*/L$. Run the algorithm on the product density. Each query $(t,y)$ with $t\ne t_*$ uses conditional moments along a line $(1-t)z+tx=y$ intersecting $w=w_*$ at a single point. Choose $b_*>0$ such that both $(w_*,\pm b_*)$ avoid all these finitely many lines.

Take smooth compactly supported functions $\psi,\phi$, with $\psi(u)=u^5$ near zero and $\phi$ even with integral one. Choose their supports small enough that
\[
 H(w,b)=\psi(w-w_*)\{\phi(b-b_*)+\phi(b+b_*)\}
\]
misses all the query lines with $t\ne t_*$. Perturb the product density by a small nonzero multiple of
\[
 G=(c^2\partial_w^2-d^2\partial_b^2)(d^2\partial_w^2-c^2\partial_b^2)H .
\]
Positivity holds for sufficiently small perturbations by compactness. The two factors contain $\partial_z=c\partial_w-d\partial_b$ and $\partial_x=d\partial_w+c\partial_b$ respectively, so both endpoint marginals remain unchanged. At $t=t_*$ evenness in $b$ preserves $\E[b\mid w]=0$, hence $\E[X-Z\mid w]$ for every $w$. All other queried velocities are unchanged by support separation. Induction gives the same adaptive transcript.

However $\int G(w,b)\,\dd b=2c^2d^2\psi^{(4)}(w-w_*)$, which vanishes at $w_*$ and has nonzero derivative there. Thus the density value at $y_*$ is unchanged while its derivative changes. The two scores differ.
\end{proof}
This is a statement about exact recovery from point evaluations. The projection method exploits structural information about the residual and allows approximation.

\section{Error analysis for the projected sampler}
\label{app:error}

\paragraph{Antithetic estimation.}
Consider the exact regression $W$ in \eqref{eq:gap} and $F_i(z)=\ip{P_i z}{P_i W(z)}$. Before clipping, \eqref{eq:pair} averages $F_i(Z)$ and $F_i(-Z)$. By symmetry, this is the even part of $F_i$ with unchanged expectation $C_i$. The odd and even parts are orthogonal in $L^2$. Assuming a finite second moment for $F_i$, the variance reduction relative to one query is exactly
\[
 \tfrac14\E\left(F_i(Z)-F_i(-Z)\right)^2 .
\]
Equivalently, the procedure eliminates the part of the cross-moment due to even responses of $W$. It is most useful for this moment when such responses are strong.

\paragraph{Finite-rank behavior.}
For $X=Z$ the optimal $b_i^*(t)=t$. Write $L=\norm{P_iZ}^2/r_i$. At the midpoint, the estimated coefficient is
\[
 \widehat b_i=\frac{2L}{1+2L+\max(L,L^2)}.
\]
For $L<1$ the gap to $1/2$ is $(1-L)/(2+6L)$, and for $L>1$ it is $(L-1)^2/[2(1+L)^2]$. Since $r_i L\sim\chi^2_{r_i}$, equality occurs with probability zero at finite rank. Integrating against this law gives $\E\widehat b_i=0.3681,0.4191,0.4634$ at ranks $2,4,12$. Concentration of $L$ and bounded convergence give the limiting value $1/2$. This calculation isolates a finite-rank effect even with perfect endpoint regression.

\paragraph{From moment errors to drift differences.}
In \eqref{eq:curve} let the estimated denominator be $\widehat A_i=k^2r_i+2kt\widehat C_i+t^2\widehat D_i$ and the exact denominator $A_i$. Subtracting fractions gives
\begin{equation}
 |\widehat b_i-b_i^*|
 \le \frac{t}{A_i\widehat A_i}
 \left[(k^2 r_i+t^2D_i)|\widehat C_i-C_i|+
             t^2|C_i|\,|\widehat D_i-D_i|\right] .
 \label{eq:ratio}
\end{equation}
This deterministic inequality holds at any interior time with positive denominators. For fixed coefficients, \eqref{eq:risk} converts coefficient error directly to excess risk. The sampling path requires a separate calculation because \pa{} reuses the starting noise.

\begin{proposition}[Discrete path comparison]
Let $Q$ and $\widehat Q$ be laws of Euler--Maruyama paths with the same initial law, grid, velocity and $g_t^2=2k$. Let $b_{ij}$ denote deterministic reference coefficients and $\widehat b_{ij}(Z)$ the estimated coefficients for band $i$ at step $j$. With $\delta_j=t_{j+1}-t_j$, $k_j=1-t_j$, and $Y_j$ the reference state,
\begin{equation}
 \KL(Q\|\widehat Q)
   =\sum_j\frac{\delta_j}{4 k_j}
          \E_Q\sum_i\big(b_{ij}-\widehat b_{ij}(Z)\big)^2\norm{P_iY_j}^2 .
 \label{eq:pathkl}
\end{equation}
The same right-hand side bounds the terminal relative entropy from above.
\end{proposition}
\begin{proof}
Condition on the entire observed history including $Z$. Both transition laws are Gaussian with covariance $2k_j\delta_j I$, and the difference of their means is $\delta_j\sum_i (b_{ij}-\widehat b_{ij}(Z))P_iY_j$. Use orthogonality, the Gaussian relative entropy formula and the chain rule. Marginalizing the path gives the final claim.
\end{proof}
Equation~\eqref{eq:pathkl} compares two discrete samplers. It keeps the dependence between the coefficient errors and the states inside the expectation and applies also when $b$ is a fixed empirical calibration table.
\section{Two-dimensional experiments}
\label{app:2d}

\begin{figure}[t]
\centering
\includegraphics[width=\textwidth]{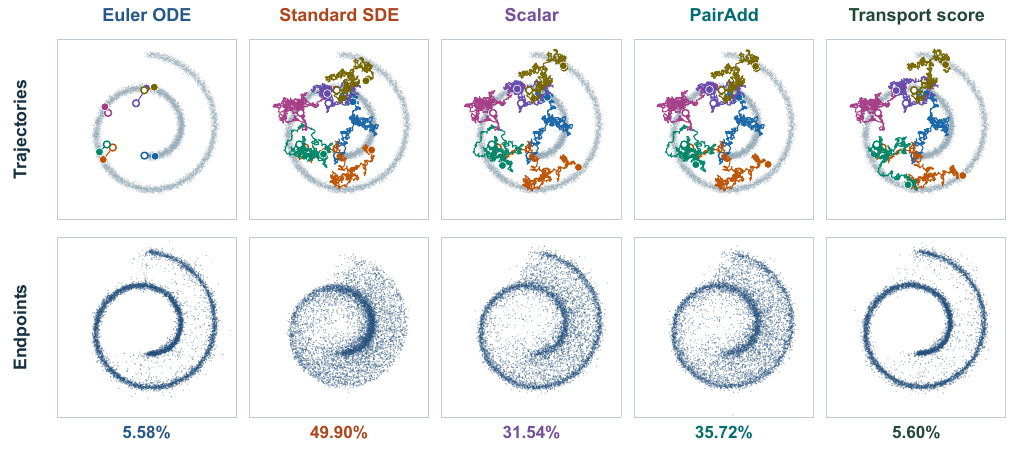}
\caption{\textbf{Paths and endpoints on the same Swiss roll 2-RF model.} The trajectories use the first six fixed starting points. Open circles mark initial positions and solid circles mark endpoints. The five columns share the starts and the four stochastic samplers use identical Brownian increments. Each trajectory connects the actual 1,024 integration steps. The endpoint panels use all 8,192 draws. Transport evaluates the score from numerical ODE density transport.}
\label{fig:paths}
\end{figure}

\paragraph{Target laws.}
The source in all cases is $\mathcal N(0,I_2)$. Let $e\sim\mathcal N(0,I_2)$ be independent of the variables below.
\begin{itemize}
 \item Gaussian uses $X=2e$.
 \item Mixture uses $X=2(\cos u,\sin u)+0.16e$ with $u$ uniform on $\{j\pi/4\}_{j=0}^7$.
 \item Swiss roll uses $X=[u(\cos u,\sin u)+0.35e]/6$ with $u$ uniform on $[1.5\pi,4.5\pi]$.
 \item Two moons uses $u$ uniform on $[0,\pi]$ and an independent fair coin to choose between $(\cos u,\sin u)$ and $(1-\cos u,0.5-\sin u)$, then adds $0.06e$.
\end{itemize}
The Swiss roll geometry statistic is the fraction of points farther than $0.15$ from the noiseless center curve. Independent target draws give $0.84\%$. We use this statistic alongside distribution distances because mass can lie near the curve and still have the wrong radial distribution.

\paragraph{Networks and training.}
A four-hidden-layer multilayer perceptron uses width 64, SiLU activations and a linear two-dimensional output. The input concatenates $y$, $2t-1$, and the sines and cosines of $(2y,4y,\pi t,2\pi t,4\pi t)$, making 17 features. With base seed 65024, we use 10,000 Adam updates per round, batch size 512, independent uniform times and squared velocity loss. The learning rate follows a cosine schedule from $0.002$ to $0.0001$ multiplied by a 200-update linear warmup factor. Evaluation uses an exponential moving average of the parameters with decay $0.995$.

Independent 1-RF and Batch OT share initialization, noise rows, data pools and times. Batch OT uses exact linear sum assignment with squared Euclidean cost. For 2-RF, the 1-RF teacher generates a fixed pool of 131,072 endpoints by 128 explicit midpoint steps. The student starts from the teacher's averaged weights and trains for another 10,000 updates. The shuffled control in Section~\ref{sec:2d} starts from the same weights and permutes entire noise vectors within each training batch, keeping teacher endpoint order and times fixed. Swiss roll experiments reuse the same fitted teacher and paired student.

\paragraph{Sampling and measurement.}
For each model we estimate the scalar table on 8,192 separate ODE trajectories with 512 midpoint intervals. The coefficient $b$ is interpolated linearly and held constant beyond the last knot. Test starts, held-out targets and Brownian increments use base-seed offsets 1250, 1260 and 1300. Summing fine increments couples the coarser grids. For all twelve models the largest per-coordinate RMS difference between the 256- and 512-step midpoint ODE endpoints is $1.83\times10^{-5}$. We use the latter as the reference in Tables~\ref{tab:four} and \ref{tab:swiss}. The separate shuffled comparison uses 256 midpoint steps.

For dependent pairs $(x_i,y_i)$ with independent rows, in each block of $m$ rows we use
\begin{equation}
 \widehat D=\frac{1}{m(m-1)}\sum_{i\ne j}
   \big[K(x_i,x_j)+K(y_i,y_j)-K(x_i,y_j)-K(y_i,x_j)\big],
 \qquad K(a,b)=\exp\left(-\frac{\norm{a-b}^2}{2(0.25)^2}\right).
 \label{eq:mmd}
\end{equation}
Removing all same-index terms avoids bias from shared starts in the cross term. We average eight contiguous blocks of 1,024 rows, or sixteen for the shuffled control. For each contrast we form all differences and averages within blocks before computing a two-sided Student interval from the block means. We keep each target's original units. Sliced $W_2$ is the square root of mean squared differences between sorted projected samples, averaged over all ranks and 128 equally spaced angles in $[0,\pi)$.

\begin{table}[t]
\centering
\caption{\textbf{Distance to real target samples.} Sliced $W_2$ at 1,024 steps, using 8,192 held-out target draws. Each triple gives Euler ODE, standard SDE and calibrated \scalar{} SDE in that order.}
\label{tab:truth}
\begin{tabular}{@{}lccc@{}}
\toprule
Target & Independent 1-RF & 2-RF & Batch OT\\
\midrule
Gaussian & .0527 / .0510 / .0509 & .0527 / .5867 / .0515 & .0559 / .5907 / .0563\\
Mixture & .0528 / .0412 / .0406 & .0522 / .2439 / .1113 & .0553 / .2296 / .1001\\
Swiss roll & .0327 / .0244 / .0258 & .0331 / .3006 / .1217 & .0324 / .2248 / .1087\\
Two moons & .0196 / .0216 / .0220 & .0199 / .2067 / .1223 & .0174 / .2048 / .1335\\
\bottomrule
\end{tabular}
\end{table}

\paragraph{Computing the Transport reference.}
We solve \eqref{eq:back} on a $769\times769$ lattice over $[-6,6]^2$ in 512 time intervals. Each update estimates the departure point by a backward predictor and trapezoidal correction, interpolates the previous log density cubically, and integrates the velocity divergence by the trapezoidal rule. The velocity and divergence are obtained from a spatial spline approximation of the frozen network. Interior spatial gradients of the tabulated log density use fourth-order central differences. The sampler queries these gradients by bilinear interpolation in space and linear interpolation between time slices. All sampling queries were in bounds.

For each model we check 384 independent forward characteristics and probe 96 sampled states at each of $t=0.25,0.5,0.75,0.9375$. On the latter we differentiate a direct 256-step inverse calculation of log density through the original network in double precision. The largest RMS discrepancies in the weighted score term $k s_t^\theta$ across these four times are $0.0102$, $0.0224$ and $0.0264$ for 1-RF, 2-RF and Batch OT. This provides a numerical accuracy check for the grid used in Figure~\ref{fig:opening}.

\subsection{Recovering local geometry with intermittent score evaluations}
\label{app:refresh}

A separate experiment tests whether it is necessary to store a complete space--time density grid for the Swiss roll. Every 16 steps, at index $j>0$, we approximate \eqref{eq:back} by four backward midpoint intervals spanning $[0,t_j]$, integrate the divergence and differentiate the result with respect to the query. Call this score $S_j$ and use $S_0=-Z$. Between refreshes let $B_\ell=k_\ell h^{\rm PA}_{t_\ell}(Y_\ell)$ be the weighted \pa{} score at index $\ell$. We use the weighted score
\[
 k_j S_j+(B_\ell-B_j),\qquad j\le\ell<j+16 .
\]
A direct control holds $k_j S_j$ constant between refreshes. The residual version uses 1,466 forward evaluations per trajectory, including one initial antithetic call and seven extra evaluations at each of 63 interior refreshes. It also needs 63 outer gradients and 504 inner vector--Jacobian products for two-dimensional traces. These computations involve second derivatives. The control saves the antithetic call.

\begin{table}[h]
\centering
\caption{\textbf{Intermittent score evaluations on the Swiss roll.} Sliced $W_2$ to target samples and percentage outside the spiral band at 1,024 steps. The last row is the dense numerical reference.}
\label{tab:refresh}
\begin{tabular}{@{}lrrrr@{}}
\toprule
& \multicolumn{2}{c}{2-RF} & \multicolumn{2}{c}{Batch OT}\\
\cmidrule(lr){2-3}\cmidrule(l){4-5}
Sampler & Sliced $W_2$ & Outside (\%) & Sliced $W_2$ & Outside (\%)\\
\midrule
Standard & .3006 & 49.90 & .2248 & 46.09\\
\scalar{} & .1217 & 31.54 & .1087 & 22.35\\
\pa{} & .1427 & 35.72 & .1030 & 26.54\\
Four intervals, held drift & .0304 & 6.02 & .0256 & 3.59\\
Four intervals, updated residual & .0299 & 5.64 & .0255 & 3.31\\
Transport & .0277 & 5.60 & .0241 & 3.61\\
\bottomrule
\end{tabular}
\end{table}

Table~\ref{tab:refresh} shows that intermittent inverse calculations recover most of the local structure for both paired models. The similar performance of the held-drift control attributes most of that gain to the refreshed density information. The gap between fresh queries and intermediate steps also matters. In a separate check at four times on the 2-RF reference SDE, the per-coordinate score MSE of a fresh four-interval calculation was $0.432$. Reusing a residual from 16 steps earlier gave $16.21$. Local score accuracy at refresh times and terminal sample quality therefore capture different aspects of the method.

\section{Image models and evaluation}
\label{app:image}

\subsection{Class-conditional CIFAR-10}
\label{app:cifar}

On CIFAR-10 \citep{cifar}, we evaluate the public independent FM and C$^2$OT exponential moving average checkpoints at 100,000 updates \citep{cheng}. We cycle through the ten classes with 64 examples per class, share initial Gaussian states across checkpoints and use no classifier-free guidance. For the diagnostic, the midpoint ODE takes 32 steps per unit time. The projector $P$ replaces each nonoverlapping $4\times4$ RGB block by its channel-wise mean, with rank $192$. The normalized statistic $B_P/r$ in Table~\ref{tab:cifar} measures the expected excess projected second-moment rate per dimension divided by $g_t^2$. Intervals use paired differences stratified by class.

\begin{table}[h]
\centering
\caption{\textbf{A projected moment test on public checkpoints.} The final column gives C$^2$OT minus independent FM with a paired 95\% interval. The statistic would vanish for a compatible conversion.}
\label{tab:cifar}
\begin{tabular}{@{}crrr@{}}
\toprule
Time & Independent FM & C$^2$OT & Difference [95\% interval]\\
\midrule
0.25 & $-.00160$ & $-.07238$ & $-.07077$ $[-.07285,-.06869]$\\
0.50 & $-.00717$ & $-.22019$ & $-.21302$ $[-.21964,-.20640]$\\
0.75 & $-.00860$ & $-.64497$ & $-.63636$ $[-.65639,-.61634]$\\
\bottomrule
\end{tabular}
\end{table}

For the terminal experiment, each model uses its own six-band table from 640 independent 64-step midpoint paths. We evaluate another 640 matched starts using 64 midpoint steps or 64 Euler--Maruyama steps. Projected energy $\E\norm{PY_1}^2/r$ under the ODE, standard SDE and calibrated SDE is $3.4744$, $2.6626$ and $3.1104$ for C$^2$OT and $3.4757$, $3.1526$ and $3.1660$ for independent FM. The reported gap reduction is $1-|E_{\rm cal}-E_{\rm ODE}|/|E_{\rm standard}-E_{\rm ODE}|$. These measurements compare each sampler with its own model at finite resolution.

\subsection{Text-to-image model and calibration}
\label{app:t2i}

We use \href{https://huggingface.co/XCLiu/2_rectified_flow_from_sd_1_5/tree/934962eb1054b67883fabb3e0860b851baf31142}{the public 2-Rectified Flow from SD 1.5 release} \citep{insta}, revision \texttt{934962eb1054}. This is the text reflow model after 70,000 plus 25,000 updates, before one-step distillation. Positive text conditioning is fixed for each comparison. The network is queried at time $1000(1-t)$ and its output used as a velocity toward data. We use a half-precision U-Net with single-precision state updates. The decoder receives the terminal latent divided by $0.18215$.

Let $M_j$ average aligned $2^j\times2^j$ blocks in each latent channel and broadcast the resulting means back to the full grid, with $M_0=I$. We use $P_j=M_{j-1}-M_j$ for $j=1,\ldots,6$ and $P_7=M_6$. Their ranks are $12288,3072,768,192,48,12,4$. The six-band CIFAR decomposition uses the analogous construction for a $32\times32$ grid. All band operations use aligned averages and summation, with no learned weights.

For \full{}, 16 fixed prompts with 32 independent noises each supply the calibration moments. We pool over conditions, estimate \eqref{eq:table} on a 64-step midpoint grid and interpolate $b_i$ linearly, holding the last value beyond $63/64$. \scalar{} pools over bands as well. Terminal gain uses the square root of the ratio of mean terminal ODE energy to mean terminal standard SDE energy in each band, estimated separately on 1,024 starts with 32 prompts and 64-step solvers. Its fit thus uses both sets of trajectories. None of these fits use COCO samples.

\paragraph{COCO split.}
Sort the 2017 validation images by ID. Among eligible human captions, choose the lowest SHA-256 digest of the UTF-8 string formed by joining \texttt{65024}, \texttt{coco2017}, the image ID and caption ID with a colon. A text screen for sensitive content changes the first choice for 12 images out of 5,000. There are 25,014 candidates and 4,981 distinct selected texts after whitespace normalization. The first three image IDs are 139, 285 and 632, with caption IDs 376968, 668473 and 305425. For zero-based groups of eight consecutive IDs, the start and diffusion seeds are $65024+300000+j$ and $65024+310000+j$ respectively for group $j$. The diffusion normals are generated in step-major order. We retain the original ordering and never redraw a flagged result.

\paragraph{Metrics.}
FID uses the 2,048-dimensional pool features of \texttt{pytorch-fid} 0.3.0. We decode original JPEGs in stored orientation, quantize generated RGB outputs to eight bits, scale by $1/255$ and use bilinear resizing to $299\times299$ without cropping or aligned corners. We use double-precision means and sample covariances. A second calculation using Cholesky factors and singular values reproduced the full and shared-subset FID values to within $5\times10^{-12}$. Paired KID uses \eqref{eq:mmd} over the common IDs with $K(a,b)=(1+a^\top b/2048)^3$. MUSIQ uses the KonIQ-10k weights in \texttt{pyiqa} 0.1.14.1. CLIP uses the cosine between normalized ViT-B/32 image and text embeddings. For the fixed-prompt experiments, we estimate paired sampling uncertainty within prompts and weight prompts equally.

\paragraph{Detail and contrast.}
For displayed pixels in $[0,255]$ let $L$ be the channel average. Let $M_j$ now act in pixel space. The detail readout is the spatial RMS of $M_1L-M_4L$, and large-scale contrast is the within-image standard deviation of $M_4L$. We average per-image readouts across complete groups. The fine-only and coarse-only ablations use 64 stochastic steps. Their six-way intersection, including ODE, standard, \scalar{} and \full{}, contains 496 of 512 starts.

\subsection{Comparing empirical drift corrections}
\label{app:empirical}

The calibration table and \pa{} both specify a weighted score correction. To quantify their difference given the observed coefficient and state distributions, we compute a worst-case assignment separately at each prompt and time. For each of 32 prompts, let $a$ index eight estimated schedules and $l$ index 32 independent ODE states. Using the left endpoints of 64 intervals, define the per-coordinate cost
\[
 c_{al}(t)=\frac1d\sum_i\big(\widehat b_i^{(a)}(t)-b_i^{\rm Full}(t)\big)^2\norm{P_iY_t^{(l)}}^2 .
\]
Replicate each coefficient row four times. Maximizing the mean assignment cost over permutations of these 32 rows computes the largest expected cost over couplings of the two uniform empirical measures. A different assignment at each time also upper bounds the maximum for a single common assignment over time. Average the resulting maxima uniformly over prompts and times.

The mean squared correction of \full{} relative to standard is $0.142621$ per coordinate. Independent matching of \pa{} to ODE states gives a mean squared difference of $0.004342$ from \full{}. Worst-case matching gives $0.004576$. The relative RMS bound is therefore $\sqrt{0.004576/0.142621}=0.1791$. The comparison is conditional on these two discrete empirical marginals and uses the calibrated drift as its reference.

\subsection{Calibration prompts}
\label{app:prompts}

The two offline drift tables use the following 16 prompts in the listed order. We draw a tensor of 512 Gaussian starts on CPU in single precision using the PyTorch seed $65024+11000$ and assign prompts cyclically. The same 16 prompts form half of the separate fixed-prompt evaluation. \pa{} uses only the condition requested for the current sample.

\begin{center}
\small
\begin{tabular}{@{}rl@{}}
\toprule
ID & Text condition\\
\midrule
1 & A photograph of a red wooden barn beside a dark pine forest under a pale cloudy sky.\\
2 & A photograph of a yellow tram on a wet cobblestone street at dusk.\\
3 & A still life photograph of oranges and a blue ceramic jug on a dark wooden table.\\
4 & A daylight photograph of a lighthouse above dark cliffs with white surf below.\\
5 & A photograph of a white kitchen with a dark counter and a bowl of lemons by the window.\\
6 & A wildlife photograph of a red fox standing in a snowy field in front of a forest.\\
7 & A photograph of a quiet lake reflecting distant mountains at sunrise.\\
8 & A photograph of a green velvet armchair in a library lit by a single warm lamp.\\
9 & A photograph of a bright blue fishing boat tied to a wooden pier on a misty morning.\\
10 & A landscape photograph of sunlit sand dunes with long shadows under a clear sky.\\
11 & A photograph of a black and white cat sleeping on a burgundy blanket.\\
12 & A photograph of an empty railway platform with yellow lights at night.\\
13 & A macro photograph of a pink lotus and large green leaves on a dark pond.\\
14 & A photograph of a cobbled courtyard surrounded by ochre stone buildings in bright sunlight.\\
15 & A photograph of an empty greenhouse with rows of tomato plants under a glass roof.\\
16 & A photograph of a black coffee mug and an open notebook on a pale linen tablecloth.\\
\bottomrule
\end{tabular}
\end{center}

\begin{thebibliography}{35}
\providecommand{\natexlab}[1]{#1}
\providecommand{\url}[1]{\texttt{#1}}
\expandafter\ifx\csname urlstyle\endcsname\relax
  \providecommand{\doi}[1]{doi: #1}\else
  \providecommand{\doi}{doi: \begingroup \urlstyle{rm}\Url}\fi

\bibitem[Albergo et~al.(2024)Albergo, Goldstein, Boffi, Ranganath, and
  Vanden-Eijnden]{albergodep}
Albergo, M.~S., Goldstein, M., Boffi, N.~M., Ranganath, R., and Vanden-Eijnden,
  E.
\newblock {Stochastic interpolants with data-dependent couplings}.
\newblock In \emph{ICML}, 2024.

\bibitem[Albergo et~al.(2025)Albergo, Boffi, and Vanden-Eijnden]{albergo}
Albergo, M.~S., Boffi, N.~M., and Vanden-Eijnden, E.
\newblock {Stochastic Interpolants: A Unifying Framework for Flows and
  Diffusions}.
\newblock \emph{Journal of Machine Learning Research}, 2025.

\bibitem[Bi{\'n}kowski et~al.(2018)Bi{\'n}kowski, Sutherland, Arbel, and
  Gretton]{kid}
Bi{\'n}kowski, M., Sutherland, D.~J., Arbel, M., and Gretton, A.
\newblock {Demystifying MMD GANs}.
\newblock In \emph{ICLR}, 2018.

\bibitem[Chen et~al.(2018)Chen, Rubanova, Bettencourt, and Duvenaud]{chen}
Chen, R. T.~Q., Rubanova, Y., Bettencourt, J., and Duvenaud, D.
\newblock {Neural Ordinary Differential Equations}.
\newblock In \emph{NeurIPS}, 2018.

\bibitem[Cheng \& Schwing(2025)Cheng and Schwing]{cheng}
Cheng, H.~K. and Schwing, A.
\newblock {The Curse of Conditions: Analyzing and Improving Optimal Transport
  for Conditional Flow-Based Generation}.
\newblock In \emph{ICCV}, 2025.

\bibitem[Chong \& Forsyth(2020)Chong and Forsyth]{chong}
Chong, M.~J. and Forsyth, D.
\newblock {Effectively Unbiased FID and Inception Score and where to find
  them}.
\newblock In \emph{CVPR}, 2020.

\bibitem[Finn et~al.(2026)Finn, Wang, Keller, and Ba]{finn}
Finn, E., Wang, B., Keller, T.~A., and Ba, D.~E.
\newblock {Where the Score Lives: A Wavelet View of Diffusion}.
\newblock \emph{arXiv preprint arXiv:2606.08309}, 2026.

\bibitem[Grathwohl et~al.(2019)Grathwohl, Chen, Bettencourt, Sutskever, and
  Duvenaud]{ffjord}
Grathwohl, W., Chen, R. T.~Q., Bettencourt, J., Sutskever, I., and Duvenaud, D.
\newblock {FFJORD: Free-form Continuous Dynamics for Scalable Reversible
  Generative Models}.
\newblock In \emph{ICLR}, 2019.

\bibitem[Gretton et~al.(2012)Gretton, Borgwardt, Rasch, Sch{\"o}lkopf, and
  Smola]{gretton}
Gretton, A., Borgwardt, K.~M., Rasch, M.~J., Sch{\"o}lkopf, B., and Smola, A.
\newblock {A Kernel Two-Sample Test}.
\newblock \emph{Journal of Machine Learning Research}, 13:\penalty0 723--773,
  2012.

\bibitem[Guth et~al.(2022)Guth, Coste, Bortoli, and Mallat]{wave}
Guth, F., Coste, S., Bortoli, V.~D., and Mallat, S.
\newblock {Wavelet Score-Based Generative Modeling}.
\newblock In \emph{NeurIPS}, 2022.

\bibitem[Heusel et~al.(2017)Heusel, Ramsauer, Unterthiner, Nessler, and
  Hochreiter]{fid}
Heusel, M., Ramsauer, H., Unterthiner, T., Nessler, B., and Hochreiter, S.
\newblock {GANs Trained by a Two Time-Scale Update Rule Converge to a Local
  Nash Equilibrium}.
\newblock In \emph{NeurIPS}, 2017.

\bibitem[Horvat \& Pfister(2024)Horvat and Pfister]{gauge}
Horvat, C. and Pfister, J.-P.
\newblock {On gauge freedom, conservativity and intrinsic dimensionality
  estimation in diffusion models}.
\newblock In \emph{ICLR}, 2024.

\bibitem[Hyv{\"a}rinen(2005)]{hyv}
Hyv{\"a}rinen, A.
\newblock {Estimation of Non-Normalized Statistical Models by Score Matching}.
\newblock \emph{Journal of Machine Learning Research}, 6:\penalty0 695--709,
  2005.

\bibitem[Jia et~al.(2026)Jia, Liu, Song, Yuan, Shen, and Wang]{jia}
Jia, J., Liu, S., Song, B., Yuan, W., Shen, L., and Wang, G.
\newblock {Antithetic Noise in Diffusion Models}.
\newblock In \emph{ICLR}, 2026.

\bibitem[Ke et~al.(2021)Ke, Wang, Wang, Milanfar, and Yang]{musiq}
Ke, J., Wang, Q., Wang, Y., Milanfar, P., and Yang, F.
\newblock {MUSIQ: Multi-scale Image Quality Transformer}.
\newblock In \emph{ICCV}, 2021.

\bibitem[Khelifa et~al.(2026)Khelifa, Turner, and Venkataramanan]{observe}
Khelifa, N.~B., Turner, R.~E., and Venkataramanan, R.
\newblock {Diffusion Models Observe Only Gradients: A Geometric Perspective on
  Score Matching Errors}.
\newblock \emph{arXiv preprint arXiv:2606.06179}, 2026.

\bibitem[Korotin \& Pammer(2025)Korotin and Pammer]{korotin}
Korotin, A. and Pammer, G.
\newblock {On the Inverse Flow Matching Problem in the One-Dimensional and
  Gaussian Cases}.
\newblock \emph{arXiv preprint arXiv:2512.23265}, 2025.

\bibitem[Krizhevsky(2009)]{cifar}
Krizhevsky, A.
\newblock {Learning Multiple Layers of Features from Tiny Images}.
\newblock Technical report, University of Toronto, 2009.

\bibitem[Li \& Zeng(2026)Li and Zeng]{stein}
Li, S. and Zeng, D.
\newblock {Mitigating the Contractivity Trap in Diffusion ODEs via Stein
  Stabilization}.
\newblock \emph{arXiv preprint arXiv:2606.07835}, 2026.

\bibitem[Lin et~al.(2014)Lin, Maire, Belongie, Bourdev, Girshick, Hays, Perona,
  Ramanan, Zitnick, and Doll{\'a}r]{coco}
Lin, T.-Y., Maire, M., Belongie, S., Bourdev, L., Girshick, R., Hays, J.,
  Perona, P., Ramanan, D., Zitnick, C.~L., and Doll{\'a}r, P.
\newblock {Microsoft COCO: Common Objects in Context}.
\newblock \emph{arXiv preprint arXiv:1405.0312}, 2014.

\bibitem[Lipman et~al.(2023)Lipman, Chen, Ben-Hamu, Nickel, and Le]{lipman}
Lipman, Y., Chen, R. T.~Q., Ben-Hamu, H., Nickel, M., and Le, M.
\newblock {Flow Matching for Generative Modeling}.
\newblock In \emph{ICLR}, 2023.

\bibitem[Liu et~al.(2025)Liu, Liu, Liang, Li, Liu, Wang, Wan, Zhang, and
  Ouyang]{flowgrpo}
Liu, J., Liu, G., Liang, J., Li, Y., Liu, J., Wang, X., Wan, P., Zhang, D., and
  Ouyang, W.
\newblock {Flow-GRPO: Training Flow Matching Models via Online RL}.
\newblock \emph{arXiv preprint arXiv:2505.05470}, 2025.

\bibitem[Liu et~al.(2023)Liu, Gong, and Liu]{liu}
Liu, X., Gong, C., and Liu, Q.
\newblock {Flow Straight and Fast: Learning to Generate and Transfer Data with
  Rectified Flow}.
\newblock In \emph{ICLR}, 2023.

\bibitem[Liu et~al.(2024)Liu, Zhang, Ma, Peng, and Liu]{insta}
Liu, X., Zhang, X., Ma, J., Peng, J., and Liu, Q.
\newblock {InstaFlow: One Step is Enough for High-Quality Diffusion-Based
  Text-to-Image Generation}.
\newblock In \emph{ICLR}, 2024.

\bibitem[Ma et~al.(2024)Ma, Goldstein, Albergo, Boffi, Vanden-Eijnden, and
  Xie]{siT}
Ma, N., Goldstein, M., Albergo, M.~S., Boffi, N.~M., Vanden-Eijnden, E., and
  Xie, S.
\newblock {SiT: Exploring Flow and Diffusion-based Generative Models with
  Scalable Interpolant Transformers}.
\newblock In \emph{ECCV}, 2024.

\bibitem[Maoutsa et~al.(2020)Maoutsa, Reich, and Opper]{maoutsa}
Maoutsa, D., Reich, S., and Opper, M.
\newblock {Interacting particle solutions of Fokker-Planck equations through
  gradient-log-density estimation}.
\newblock \emph{Entropy}, 22\penalty0 (8):\penalty0 802, 2020.

\bibitem[Mousavi-Hosseini et~al.(2026)Mousavi-Hosseini, Zhang, Klein, and
  Cuturi]{sd}
Mousavi-Hosseini, A., Zhang, S.~Y., Klein, M., and Cuturi, M.
\newblock {Flow Matching with Semidiscrete Couplings}.
\newblock In \emph{ICLR}, 2026.

\bibitem[Pooladian et~al.(2023)Pooladian, Ben-Hamu, Domingo-Enrich, Amos,
  Lipman, and Chen]{pool}
Pooladian, A.-A., Ben-Hamu, H., Domingo-Enrich, C., Amos, B., Lipman, Y., and
  Chen, R. T.~Q.
\newblock {Multisample Flow Matching: Straightening Flows with Minibatch
  Couplings}.
\newblock In \emph{ICML}, 2023.

\bibitem[Radford et~al.(2021)Radford, Kim, Hallacy, Ramesh, Goh, Agarwal,
  Sastry, Askell, Mishkin, Clark, Krueger, and Sutskever]{clip}
Radford, A., Kim, J.~W., Hallacy, C., Ramesh, A., Goh, G., Agarwal, S., Sastry,
  G., Askell, A., Mishkin, P., Clark, J., Krueger, G., and Sutskever, I.
\newblock {Learning Transferable Visual Models From Natural Language
  Supervision}.
\newblock In \emph{ICML}, 2021.

\bibitem[Shashaani et~al.(2026)Shashaani, Tasca, and Tayyub]{afr}
Shashaani, S., Tasca, M., and Tayyub, J.
\newblock {Antithetic Flow-Matching Residuals for Multi-Class Anomaly
  Detection}.
\newblock \emph{arXiv preprint arXiv:2612.01546}, 2026.

\bibitem[Singh \& Fischer(2024)Singh and Fischer]{singh}
Singh, S. and Fischer, I.
\newblock {Stochastic Sampling from Deterministic Flow Models}.
\newblock \emph{arXiv preprint arXiv:2410.02217}, 2024.

\bibitem[Song et~al.(2021)Song, Sohl-Dickstein, Kingma, Kumar, Ermon, and
  Poole]{song}
Song, Y., Sohl-Dickstein, J., Kingma, D.~P., Kumar, A., Ermon, S., and Poole,
  B.
\newblock {Score-Based Generative Modeling through Stochastic Differential
  Equations}.
\newblock In \emph{ICLR}, 2021.

\bibitem[Tong et~al.(2024)Tong, Fatras, Malkin, Huguet, Zhang, Rector-Brooks,
  Wolf, and Bengio]{tong}
Tong, A., Fatras, K., Malkin, N., Huguet, G., Zhang, Y., Rector-Brooks, J.,
  Wolf, G., and Bengio, Y.
\newblock {Improving and generalizing flow-based generative models with
  minibatch optimal transport}.
\newblock \emph{Transactions on Machine Learning Research}, 2024.

\bibitem[Vaitl et~al.(2022)Vaitl, Nicoli, Nakajima, and Kessel]{vaitl}
Vaitl, L., Nicoli, K.~A., Nakajima, S., and Kessel, P.
\newblock {Path-Gradient Estimators for Continuous Normalizing Flows}.
\newblock In \emph{ICML}, 2022.

\bibitem[Yue et~al.(2025)Yue, Dong, and Xu]{oat}
Yue, A., Dong, A., and Xu, H.
\newblock {OAT-FM: Optimal Acceleration Transport for Improved Flow Matching}.
\newblock \emph{arXiv preprint arXiv:2509.24936}, 2025.

\end{thebibliography}
\end{document}